\pdfoutput=1
\documentclass[runningheads]{llncs}

\usepackage{accv}

\usepackage{accvabbrv}
\usepackage{lmodern}

\usepackage{graphicx}
\usepackage{booktabs}
\usepackage{array}
\usepackage{amssymb}
\usepackage{tikz}
\usepackage{xcolor}
\usetikzlibrary{arrows.meta, positioning, fit, shapes.geometric, shapes.multipart, backgrounds, calc, matrix, decorations.pathreplacing}

\usepackage[hidelinks]{hyperref}
\hypersetup{
    pdfauthor={Muhammad Rifqi Fauzi, Novanto Yudistira, Gembong Edhi Setyawan, Yuta Nakashima},
    pdftitle={MSO-Diff: Tuning-Free Controlled Multi-Subject and Multi-Object Personalization in Text-to-Image Diffusion Models},
    pdfsubject={Asian Conference on Computer Vision (ACCV 2026)},
    pdfkeywords={Diffusion Models, Text-to-Image Personalization, Multi-Concept Composition, Tuning-Free}
}

\usepackage{orcidlink}

\begin{document}

\title{MSO-Diff: Tuning-Free Controlled Multi-Subject and Multi-Object Personalization in Text-to-Image Diffusion Models}

\titlerunning{MSO-Diff: Tuning-Free Multi-Subject and Object Personalization}

\author{
    Muhammad Rifqi Fauzi\inst{1}\orcidlink{0009-0004-5391-185X} \and
    Novanto Yudistira\inst{1}\orcidlink{0000-0001-5330-5930} \and
    Gembong Edhi Setyawan\inst{1}\orcidlink{0000-0003-4989-8272} \and
    Yuta Nakashima\inst{2}\orcidlink{0000-0001-8000-3567}
}

\authorrunning{M.R. Fauzi et al.}

\institute{
    Universitas Brawijaya, Malang, Indonesia
    \email{mrifqifauzi@student.ub.ac.id, \{yudistira,gembong\}@ub.ac.id}
    \and
    University of Osaka, Osaka, Japan
    \email{n-yuta@ids.osaka-u.ac.jp}
}

\maketitle

\begin{abstract}
    Text-to-image diffusion models can personalize a single subject with high fidelity, but they remain unreliable when several reference subjects and wearable objects must coexist in one image. The main failure modes are \textit{identity bleeding}, where visual features of different references mix through self-attention, and \textit{attribute leakage}, where accessories or attributes are attached to the wrong subject through unconstrained cross-attention. We present \textsc{MSO-Diff}, a simple tuning-free attention-routing framework that jointly separates reference identity flow and subject-object token binding. Its Multi-Object-Subject Attention Module (MOSAM) combines two inference-time interventions: Multi-Object-Subject Self-Attention (MOSSA), which routes reference key-value features only to their assigned target boxes using a hard spatial logit mask, and Token Group Cross-Attention (TGCA), which binds subject and attribute token groups to the same spatial region through local boosting and out-of-region suppression. On a controlled multi-concept benchmark, \textsc{MSO-Diff} improves identity preservation and spatial grounding over tuning-based and tuning-free baselines while retaining competitive text alignment. Qualitative results further show that the proposed routing reduces cross-subject feature mixing and accessory swaps in challenging multi-subject multi-object prompts.
\end{abstract}

\section{Introduction}
\label{sec:intro}
The emergence of large-scale text-to-image (T2I) diffusion models~\cite{ho2020denoising, song2020denoising, dhariwal2021diffusion} including Stable Diffusion~\cite{rombach2022high}, DALL-E 2~\cite{ramesh2022hierarchical}, and Imagen~\cite{saharia2022photorealistic} has dramatically elevated the ceiling of AI-generated visual content. By learning rich semantic correspondences between natural language and pixel space, these models can synthesize photorealistic and artistically compelling imagery from free-form text prompts alone. Despite this remarkable generative capacity, a fundamental limitation persists: standard diffusion models fail to reliably compose multiple subjects with distinct, reference-driven identities within a single generated frame. This failure manifests as two deeply intertwined phenomena. The first is \textit{Attribute Leakage}, or attribute misbinding, in which the cross-attention mechanism conflates token representations from separate subjects, producing a single blended entity that carries mixed attributes from all prompted concepts~\cite{hertz2022prompt, chefer2023attend, feng2023structurediffusion}. The second phenomenon is \textit{Identity Bleeding}, or feature leakage, in which the self-attention mechanism inside the U-Net allows visual features such as texture, facial geometry, and structural identity from one subject region to contaminate another~\cite{kumari2023multi, ding2024freecustom, wang2025msdiffusion}. This problem becomes especially acute when two or more distinct reference images must co-exist within a single composition.

Existing personalization methods such as DreamBooth~\cite{ruiz2023dreambooth} and LoRA~\cite{hu2022lora} excel at single-subject generation but struggle with multi-subject interference, as combining multiple fine-tuned models compounds identity degradation~\cite{gu2024mixofshow, lim2025conceptsplit}. Recent zero-shot and layout-guided approaches attempt to mitigate this by decoupling cross-attention~\cite{ye2023ipadapter, huang2025resolving}, modifying self-attention matrices~\cite{ding2024freecustom}, or introducing trainable spatial resamplers~\cite{wang2025msdiffusion, xiao2024fastcomposer, hu2025personahoi}. Concurrently, linguistic and token-level methods tackle attribute leakage by guiding cross-attention maps to enforce semantic binding~\cite{hu2024token}. However, a critical gap remains: these frameworks typically address either reference injection, semantic binding, or layout control in isolation. They either require computationally expensive per-concept training, rely on additional network modules that limit plug-and-play adaptability, or lack strict spatial boundaries during self-attention computation, naturally allowing high-resolution visual features to bleed across regions in complex compositions.

To address this gap, we introduce \textsc{MSO-Diff} (Multi-Subject and Object Diffusion), a simple inference-time attention-routing framework that jointly separates reference identity flow from subject-object token binding. Our Multi-Object-Subject Attention Module (MOSAM) integrates two complementary components: Multi-Object-Subject Self-Attention (MOSSA), which routes target queries to key-value pairs drawn from the appropriate reference image, and Token Group Cross-Attention (TGCA), which coordinates cross-attention maps so subject and attribute tokens activate in their designated regions. MOSSA applies an extreme negative spatial mask to out-of-box reference logits before the Softmax operation, approximating zero attention mass for blocked reference keys in the selected modified self-attention layers. MSO-Diff also employs soft context preservation, blending user-provided reference masks with global context to reduce disembodiment artifacts around face, hair, neck, and clothing boundaries.

Our main contributions are as follows:
\begin{enumerate}
    \setlength{\itemsep}{0pt}
          \setlength{\parskip}{0pt}
          \setlength{\parsep}{0pt}
    \item A simple training-free attention-routing framework that jointly separates reference identity flow and subject-object token binding.
    \item MOSSA, a self-attention router that masks out-of-box reference features before the Softmax operation.
    \item TGCA, a cross-attention router that boosts or suppresses subject-attribute token groups by region.
    \item A controlled evaluation across SSSO, MS, and MSMO scenarios, showing stronger identity preservation and layout adherence against representative baselines, together with a component ablation on the MSMO benchmark.
\end{enumerate}

\section{Related Works}

\textbf{Tuning-Based Personalization Methods}. Early subject-driven image generation relied on computationally expensive test-time fine-tuning, utilizing full U-Net weight updates, textual inversion, or low-rank adaptations to learn novel concepts~\cite{ruiz2023dreambooth, gal2023image, hu2022lora}. While effective for isolating single subjects, these paradigms degrade during multi-subject composition due to severe concept interference and weight overwriting. Although recent methods attempt to mitigate these conflicts via joint training optimizations, gradient fusion, or token-specific attention modifications~\cite{kumari2023multi, gu2024mixofshow, tewel2023perfusion}, the fundamental bottleneck of per-concept training persists. This high computational overhead and the struggle to preserve distinct identities in zero-shot scenarios highlight the critical need for scalable, tuning-free alternatives.

\noindent\textbf{Semantic Binding and Attention Disentanglement}. To address Attribute Leakage, where attributes from distinct subjects become conflated, recent works resolve semantic associations directly within the attention layers. Foundational and linguistic-driven methods guide cross-attention maps or utilize syntactic parsing to ensure the U-Net processes structured semantic phrases rather than blending isolated words~\cite{hertz2022prompt, chefer2023attend, rassin2024syngen, feng2023structurediffusion}. To further disentangle concepts without tuning, contemporary frameworks manipulate internal attention features by adapting token values, aggregating redundant tokens, or implementing weighted-merge strategies to enforce semantic consistency and enhance detail fidelity~\cite{cao2023masactrl, huang2025resolving, lim2025conceptsplit, hu2024token, chen2025detailplusplus}. However, because these token-level interventions operate without explicit geometric bounding box constraints, they provide no explicit geometric constraint on where reference features may be attended, leaving them susceptible to structural Identity Bleeding in complex compositions.

\noindent\textbf{Multi-Reference Personalization}. To bypass extensive fine-tuning in multi-reference personalization, recent advancements leverage pre-trained adapters and low-rank adaptations to inject reference features~\cite{xiao2024fastcomposer, zhang2023ssrencoder, loracomposer2025}, while employing spatial orchestration, concept fusion, and specialized routing hooks to manage complex layouts and physical occlusions~\cite{wang2025msdiffusion, conceptweaver2024, conceptconductor2025, mc2_2024, hu2025personahoi, omg2024}. Concurrently, tuning-free architectures attempt to decouple concepts through token-wise adaptation and background dilution to mitigate attention interference~\cite{lim2025conceptsplit, huang2025resolving, flipconcept2025, ding2024freecustom}. However, most existing architectures either require trained adapters for robust multi-reference routing or lack strict spatial boundaries inside self-attention, allowing high-resolution features to leak across regions. \textsc{MSO-Diff} diverges from these approaches by imposing a hard spatial mask on reference key-value access in selected self-attention layers while simultaneously utilizing Token Group Cross-Attention (TGCA) to enforce region-specific semantic binding.

\begin{table}[t]
    \centering
    \caption{Capability comparison with closely related multi-concept personalization methods. The table summarizes method design rather than claiming quantitative superiority. ``Partial'' indicates support through weaker, indirect, or non-hard constraints.}
    \label{tab:capability_comparison}
    \resizebox{\columnwidth}{!}{%
        \begin{tabular}{l|ccccccc}
            \toprule
            Method                                  & \shortstack{Tuning-\\free} & \shortstack{Multi-\\subject} & \shortstack{Multi-\\object} & \shortstack{Explicit\\layout} & \shortstack{Self-attn.\\masking} & \shortstack{Token-obj.\\binding} & \shortstack{No add.\\training} \\
            \midrule
            FreeCustom~\cite{ding2024freecustom}    & Yes                        & Yes                          & Yes                         & No                            & Partial                          & Partial                          & Yes                            \\
            Concept Weaver~\cite{conceptweaver2024} & Yes                        & Yes                          & Yes                         & Partial                       & No                               & Partial                          & Yes                            \\
            OMG~\cite{omg2024}                      & Yes                        & Yes                          & Yes                         & Partial                       & No                               & Partial                          & Yes                            \\
            MS-Diffusion~\cite{wang2025msdiffusion} & Partial                    & Yes                          & Yes                         & Yes                           & No                               & No                               & No                             \\
            \textbf{MSO-Diff (Ours)}                & Yes                        & Yes                          & Yes                         & Yes                           & Yes                              & Yes                              & Yes                            \\
            \bottomrule
        \end{tabular}%
    }
\end{table}
\section{Proposed Method: MSO-Diff}
\label{sec:proposed_method}

In this section, we present the detailed architecture of \textsc{MSO-Diff} (Multi-Subject and Object Diffusion), a training-free, spatially-guided personalization framework designed for multi-subject composition and precise subject-object attribute binding. Existing training-free personalization approaches encounter two persistent visual anomalies when composing multiple identities into a single coherent scene.

The first anomaly is \textbf{Identity Bleeding}, which occurs when visual features of multiple reference subjects interfere with one another during denoising. Because standard self-attention mechanisms aggregate reference features globally, target queries attend to all reference keys, resulting in synthesized faces that are blended composites. This is particularly pronounced in the deep decoder layers of the U-Net. The second anomaly is \textbf{Attribute Leakage} (attribute misbinding), where prompt-specified adjectives or wearable object attributes become misaligned with their intended subject. In a prompt like \textit{``a man wearing sunglasses, a woman wearing a scarf''}, the cross-attention maps for \textit{``sunglasses''} and \textit{``scarf''} activate globally across the latent grid, causing the subjects to swap or share attributes.

\begin{figure*}[t]
    \centering
    \includegraphics[width=\textwidth]{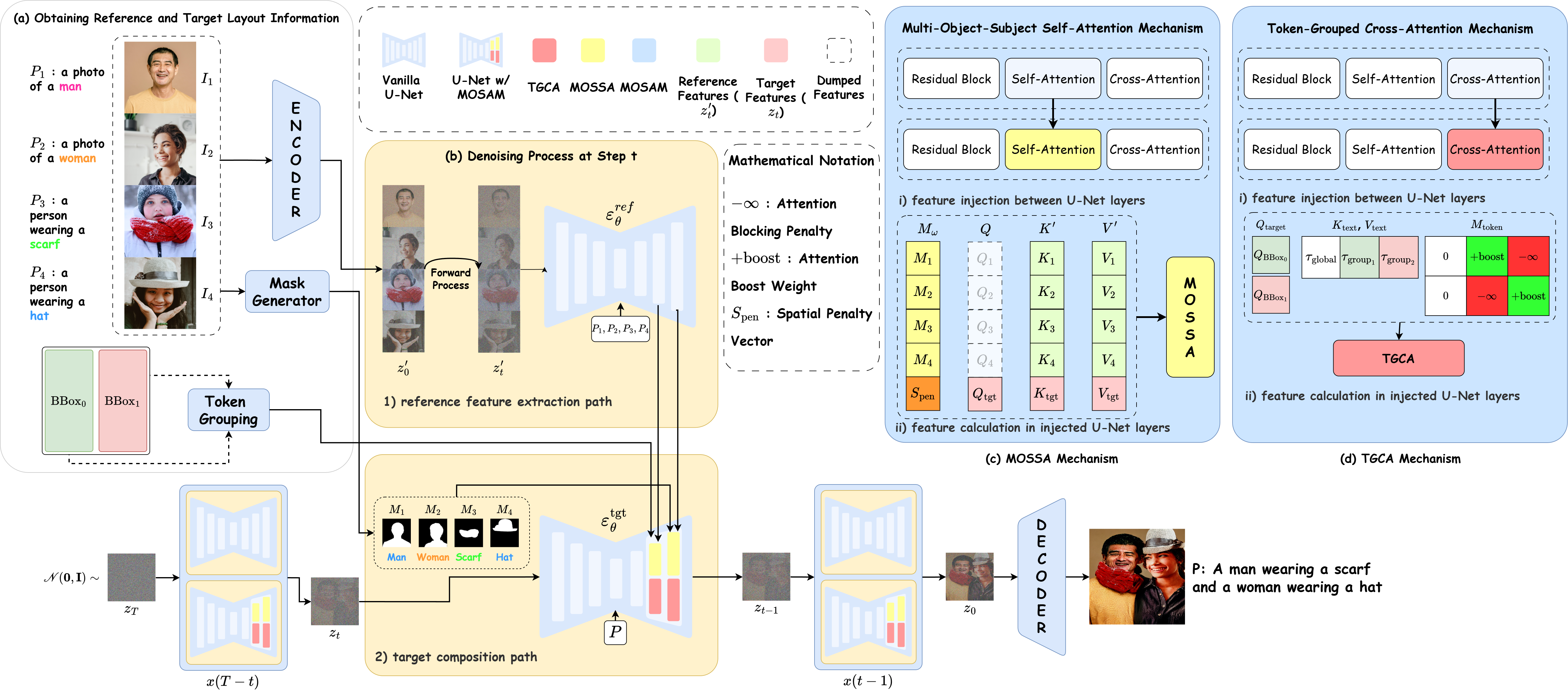}
    \caption{\textsc{MSO-Diff} Pipeline Overview. (a) Spatial layouts and token mapping. (b) Dual-path denoising process with MOSAM. (c) Multi-Object-Subject Self-Attention (MOSSA) with spatial penalty vector $S_{\text{pen}}$ where reference queries are discarded. (d) Token Group Cross-Attention (TGCA) with token routing matrix $M_{\text{token}}$ applying attention boost and suppression.}
    \label{fig:method_overview}
\end{figure*}

To resolve these limitations, \textsc{MSO-Diff} introduces the Multi-Object-Subject Attention Module (MOSAM) operating on complementary attention layers within the Stable Diffusion U-Net. As illustrated in Fig.~\ref{fig:method_overview}, our framework bifurcates the denoising pipeline into: (a) a \textit{reference feature extraction path} using a reference U-Net branch $\epsilon_\theta^{\text{ref}}$ under reference prompts $P_1, \dots, P_N$, and (b) a \textit{target composition path} where the target latent is denoised under target prompt $P$ using a target U-Net branch modified with MOSAM. Within this architecture, MOSAM integrates Multi-Object-Subject Self-Attention (MOSSA) and Token Group Cross-Attention (TGCA) to enforce identity routing and attribute-to-subject binding.

\begin{figure}[t]
    \centering
    \fbox{%
        \begin{minipage}{0.94\linewidth}
            \textbf{Algorithm 1: MSO-Diff Inference with MOSSA and TGCA}
            \vspace{2pt}

            \textbf{Input:} reference images $\{I_i\}_{i=1}^{N}$, reference masks $\{M_i\}_{i=1}^{N}$, target boxes $\{B_i\}_{i=1}^{N}$, token groups $\mathcal{G}$, target prompt $P$, diffusion steps $T$, modified layer set $\Psi$.

            \textbf{Output:} personalized image $\hat{x}$.
            \vspace{2pt}

            \begin{enumerate}
                \setlength{\itemsep}{0pt}
                      \setlength{\parskip}{0pt}
                      \setlength{\parsep}{0pt}
                \item Encode references and initialize target latent $z_T$.
                \item For each denoising step $t=T,\dots,1$:
                \item \quad Extract reference keys and values from the reference branch.
                \item \quad For each U-Net layer $l \in \Psi$, apply MOSSA with boxes $\{B_i\}$ and hard penalty $\gamma_{\text{hard}}$.
                \item \quad In cross-attention layers, apply TGCA using token groups $\mathcal{G}$ and their target regions.
                \item \quad Update the target latent with the scheduler step.
                \item Decode the final latent $z_0$ to obtain $\hat{x}$.
            \end{enumerate}
        \end{minipage}
    }
    \label{alg:msodiff}
\end{figure}

\subsection{Preliminaries: Latent Diffusion and Attention Mechanisms}
\label{subsec:preliminaries}

Latent Diffusion Models (LDMs) perform denoising in a low-dimensional latent space managed by an autoencoder. An encoder $\mathcal{E}$ maps an image $x_0$ to $z_0 = \mathcal{E}(x_0)$. The reverse process is governed by a U-Net backbone $\epsilon_\theta(z_t, t, \mathcal{C})$ predicting the noise component at timestep $t$, conditioned on CLIP text embeddings $\mathcal{C}$. The U-Net's spatial transformer blocks contain self-attention and cross-attention layers. Let $z \in \mathbb{R}^{H \times W \times C}$ be the latent feature map at a given layer, reshaped into a spatial sequence of length $L = H \times W$. In self-attention, queries $Q$, keys $K$, and values $V$ are projected using learned matrices $W_Q, W_K, W_V$:
\begin{equation}
    Q = z W_Q, \quad K = z W_K, \quad V = z W_V
\end{equation}
The self-attention output captures spatial dependencies and is computed as:
\begin{equation}
    \text{Attention}(Q, K, V) = \text{Softmax}\left(\frac{Q K^T}{\sqrt{d}}\right) V
\end{equation}

Similarly, cross-attention layers align spatial queries $Q$ with text-derived keys $K_{\text{text}}$ and values $V_{\text{text}}$ projected from CLIP text embedding sequence $\mathbf{c} \in \mathbb{R}^{L_{\text{text}} \times D_{\text{text}}}$:
\begin{equation}
    K_{\text{text}} = \mathbf{c} W_K^{(CA)}, \quad V_{\text{text}} = \mathbf{c} W_V^{(CA)}
\end{equation}
The cross-attention output aligns semantic word influences to spatial locations:
\begin{equation}
    \text{CrossAttention}(Q, K_{\text{text}}, V_{\text{text}}) = \text{Softmax}\left(\frac{Q K_{\text{text}}^T}{\sqrt{d}}\right) V_{\text{text}}
\end{equation}
In \textsc{MSO-Diff}, self-attention is modified to control visual identity routing, while cross-attention is modified to enforce precise attribute-to-subject binding constraints.

\subsection{Limitations of Multi-Reference Self-Attention (MRSA)}
\label{subsec:lim_mrsa}

In tuning-free personalization frameworks like FreeCustom~\cite{ding2024freecustom}, Multi-Reference Self-Attention (MRSA) is used to inject identity features. Given $N$ reference images $\{I_i\}_{i=1}^N$ with corresponding concept masks $\{M_i\}_{i=1}^N$, key-value pairs from reference latents are concatenated with target tokens:
\begin{align}
    K_{\text{cat}} & = [ K_{\text{target}}, K_{\text{ref}, 1}, \dots, K_{\text{ref}, N} ] \\
    V_{\text{cat}} & = [ V_{\text{target}}, V_{\text{ref}, 1}, \dots, V_{\text{ref}, N} ]
\end{align}
To prioritize reference subjects over background styles, MRSA applies a weighted mask matrix $M_w = [1, \omega_1 M_1, \dots, \omega_N M_N]$ with concept boosting weights $\omega_i \in [2.0, 3.0]$ on the attention logits:
\begin{equation}
    \text{MRSA}(Q, K_{\text{cat}}, V_{\text{cat}}, M_w) = \text{Softmax}\left( M_w \odot \frac{Q K_{\text{cat}}^T}{\sqrt{d}} \right) V_{\text{cat}}
\end{equation}

However, MRSA aggregates features globally without spatial constraints. Any target query token $q_x$ can attend to all reference keys, causing visual features from different reference subjects to blend. In multi-subject compositions, this lack of routing leads to \textit{Identity Bleeding} (e.g., hybridizing distinct faces) and unstable spatial layouts that fluctuate stochastically across different generation seeds.

\subsection{Multi-Object-Subject Self-Attention (MOSSA)}
\label{subsec:mossa}

To enforce spatial routing, \textsc{MSO-Diff} proposes \textbf{Multi-Object-Subject Self-Attention (MOSSA)} as part of the MOSAM module. Users specify a target layout with $N$ bounding boxes $\{B_1, \dots, B_N\}$, mapping each reference subject to its designated output region. For a U-Net layer $l$ of resolution $H_l \times W_l$, normalized boxes $B_i = [x_{i, 1}, y_{i, 1}, x_{i, 2}, y_{i, 2}]$ are scaled to the grid:
\begin{equation}
    \tilde{B}_{i} = \left[ \lfloor x_{i, 1} \cdot W_l \rfloor, \lfloor y_{i, 1} \cdot H_l \rfloor, \lceil x_{i, 2} \cdot W_l \rceil, \lceil y_{i, 2} \cdot H_l \rceil \right]
\end{equation}

As diagrammed in Fig.~\ref{fig:method_overview}(c), MOSSA performs cross-branch feature injection. The reference keys $K_i$ and values $V_i$ are injected into the target branch's self-attention block to form $K_{\text{cat}}$ and $V_{\text{cat}}$, while the reference queries $Q_i$ are discarded (\textit{dumped features}). To restrict where each reference can be attended, we introduce a spatial penalty vector/matrix $S_{\text{pen}}$ (represented as $P$) directly in the pre-softmax attention computation:
\begin{equation}
    \text{Attention}(Q_{\text{tgt}}, K_{\text{cat}}, V_{\text{cat}}) = \text{Softmax}\left( M_w \odot \frac{Q_{\text{tgt}} K_{\text{cat}}^T}{\sqrt{d}} + P \right) V_{\text{cat}}
\end{equation}
where $P \in \mathbb{R}^{L_{\text{target}} \times L_{\text{cat}}}$ implements $S_{\text{pen}}$ on the attention logits:
\begin{equation}
    P(x, y) =
    \begin{cases}
        0,      & \text{if } x \in \tilde{B}_i \text{ and } y \in \mathcal{K}_{\text{ref}, i}    \\
        \gamma, & \text{if } x \notin \tilde{B}_i \text{ and } y \in \mathcal{K}_{\text{ref}, i} \\
        0,      & \text{if } y \in \mathcal{K}_{\text{target}}
    \end{cases}
\end{equation}
Here, $\mathcal{K}_{\text{ref}, i}$ and $\mathcal{K}_{\text{target}}$ denote the key indices for reference $I_i$ and the target sequence, respectively, and $\gamma \in \mathbb{R}^-$ is the spatial penalty coefficient. We use $\gamma_{\text{hard}}=-10^9$ as a numerically stable approximation of hard suppression, and evaluate a softer $\gamma=-10$ variant in the ablation study.

Adding a large negative penalty $P(x, y) = \gamma_{\text{hard}}$ to the logits drives the corresponding softmax attention weights to zero for out-of-region reference keys. Concretely, for attention logit $a_{xy}$, the masked mass is proportional to $\exp(a_{xy}+\gamma_{\text{hard}})$; therefore, as $\gamma_{\text{hard}}\rightarrow-\infty$, the out-of-region reference attention mass converges to zero after Softmax. Thus, query tokens outside the designated bounding box $\tilde{B}_i$ cannot effectively attend to reference $I_i$. MOSSA therefore blocks direct out-of-region reference attention in the modified layers, which empirically reduces identity bleeding (Sec.~\ref{sec:experiments}).

\subsection{Selective Attention Replacement Block Placement}
\label{subsec:sel_replace}

Replacing all self-attention layers with MOSSA degrades structural coherence, manifesting as layout distortions or anatomical deformities. The U-Net encoder and high-resolution decoder layers process low-frequency textures and edges; applying spatial penalties here disrupts texture continuity. Conversely, the deep decoder blocks capture high-level semantic layout and identity features. Thus, we selectively replace self-attention with MOSSA only in the six deepest U-Net decoder blocks:
\begin{equation}
    \Psi = \{ l_{\text{decoder}} \mid l_{\text{decoder}} \in [10, 11, 12, 13, 14, 15] \}
\end{equation}
This selective placement preserves the pre-trained structural prior in shallow layers while routing visual identities in deep layers.

\subsection{Context Preservation via Soft Attention Blending}
\label{subsec:context_preservation}

In practice, reference concept masks $M_i$ are tightly cropped to include only identity-critical regions (e.g., a subject's face). Restricting attention strictly to these bounds starves the decoder of transition features (e.g., hair boundary, neck, and shoulders), yielding disembodiment artifacts where the face appears detached from the synthesized body. To resolve this, we introduce a context preservation coefficient $\alpha \in [0.0, 1.0]$ to softly blend the reference context. The final reference extraction mask $M_{i, \text{final}}$ is defined as:
\begin{equation}
    M_{i, \text{final}} = \alpha \cdot M_{i} + (1 - \alpha) \cdot J
\end{equation}
where $J$ is an all-ones matrix. Setting $\alpha = 0.85$ allows the model to softly attend to the reference context beyond the face crop, resolving disembodiment while retaining high-fidelity identity features.

\subsection{Token Group Cross-Attention (TGCA)}
\label{subsec:tgca}

While MOSSA routes visual features in self-attention, standard cross-attention broadcasts text prompt tokens globally across the latent grid. For prompts containing multiple subjects and attributes (e.g., \textit{``a man wearing sunglasses, a woman wearing a scarf''}), query tokens can attend indiscriminately to all words, leading to \textit{Attribute Leakage} where accessories or attributes propagate to incorrect subjects.

To bind attributes to their corresponding subjects, we introduce \textbf{Token Group Cross-Attention (TGCA)} in the cross-attention layers. TGCA groups prompt token indices of a subject noun and its attributes $\mathcal{G} = \{ (g_j, B_{k_j}) \}$, mapping them to the subject's bounding box $B_{k_j}$ as shown in Fig.~\ref{fig:method_overview}(d). The cross-attention logit computation is modified using a token routing matrix $P_{\text{text}} \in \mathbb{R}^{L_{\text{target}} \times L_{\text{text}}}$:
\begin{equation}
    \text{CrossAttention}(Q, K_{\text{text}}, V_{\text{text}}) = \text{Softmax}\left( \frac{Q K_{\text{text}}^T}{\sqrt{d}} + P_{\text{text}} \right) V_{\text{text}}
\end{equation}
The entries of the routing matrix $P_{\text{text}}(x, t)$ are defined as:
\begin{equation}
    P_{\text{text}}(x, t) =
    \begin{cases}
        \beta_j,              & \text{if } x \in \tilde{B}_{k_j} \text{ and } t \in \text{index}(g_j)           \\
        \gamma_{\text{text}}, & \text{if } x \notin \tilde{B}_{k_j} \text{ and } t \in \text{index}(g_j)        \\
        0,                    & \text{if } t \notin \bigcup_j \text{index}(g_j) \text{ (global/context tokens)}
    \end{cases}
\end{equation}
Here, $\beta_j \ge 0$ is a positive boosting weight that amplifies the cross-attention response of designated attributes within their target boxes, while $\gamma_{\text{text}}=\gamma_{\text{hard}}$ acts as a blocking penalty to suppress attribute generation in out-of-box query regions. Global tokens $\tau_{\text{global}}$ (background words, articles) remain unconstrained ($0$) to preserve overall language coherence.

\section{Experiments}
\label{sec:experiments}

\begin{figure*}[tbp]
    \centering
    \setlength{\tabcolsep}{3pt}
    \resizebox{\linewidth}{!}{%
        \begin{tabular}{m{2.2cm}cccccc}
            \textbf{Target Prompt}                                                         & \textbf{Reference Images} & \textbf{Ours} & \textbf{FastComposer} & \textbf{MS-Diffusion} & \textbf{FreeCustom} & \textbf{MIP-Adapter} \\
            \midrule
            A man wearing a hat.                                                           &
            \raisebox{-.5\height}{\includegraphics[width=0.12\textwidth]{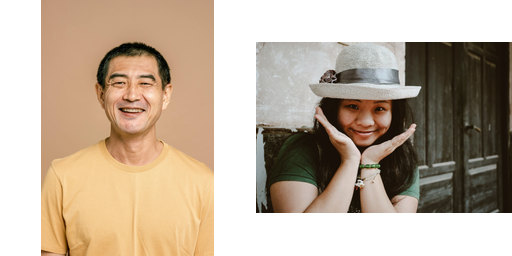}}  &
            \raisebox{-.5\height}{\includegraphics[width=0.12\textwidth]{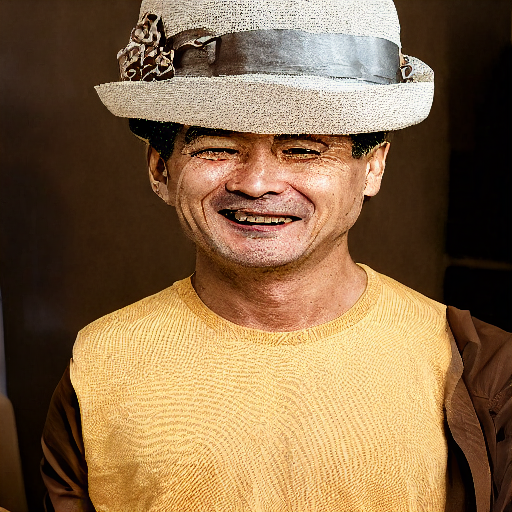}} &
            \raisebox{-.5\height}{\includegraphics[width=0.12\textwidth]{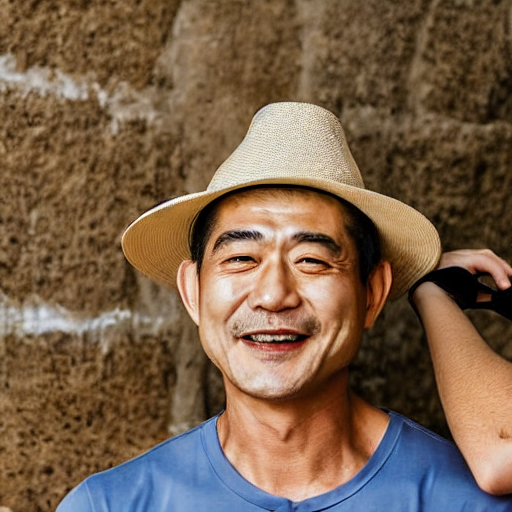}}   &
            \raisebox{-.5\height}{\includegraphics[width=0.12\textwidth]{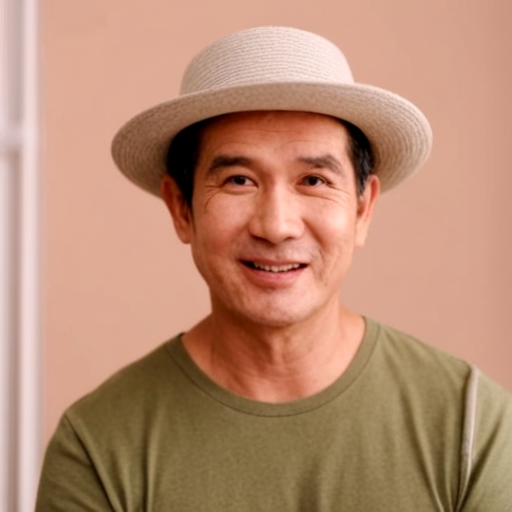}}  &
            \raisebox{-.5\height}{\includegraphics[width=0.12\textwidth]{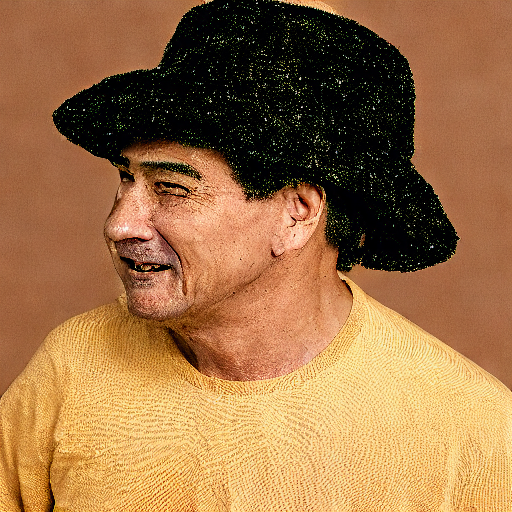}} &
            \raisebox{-.5\height}{\includegraphics[width=0.12\textwidth]{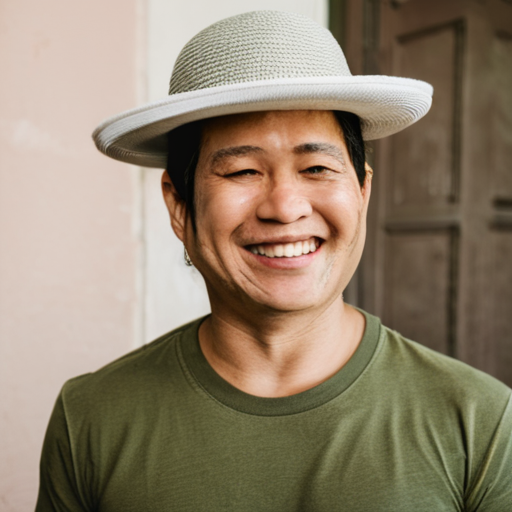}}                                                                                                                                           \\
            \midrule
            A photo of a man and a woman.                                                  &
            \raisebox{-.5\height}{\includegraphics[width=0.12\textwidth]{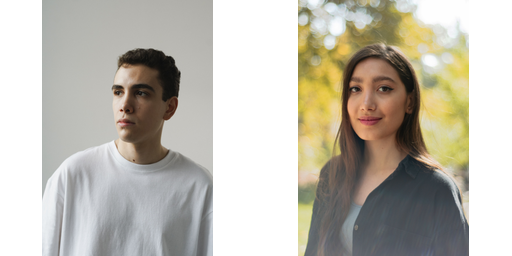}}  &
            \raisebox{-.5\height}{\includegraphics[width=0.12\textwidth]{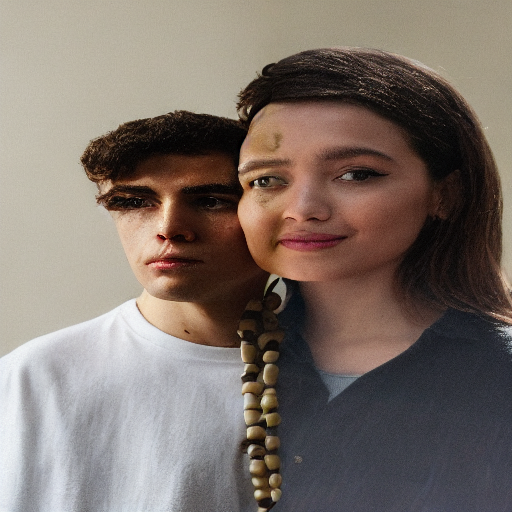}} &
            \raisebox{-.5\height}{\includegraphics[width=0.12\textwidth]{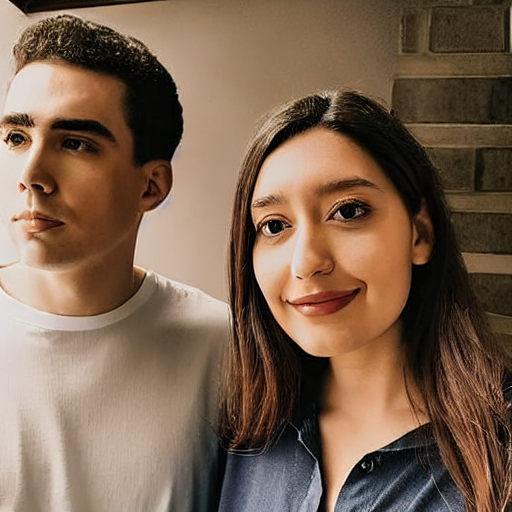}}   &
            \raisebox{-.5\height}{\includegraphics[width=0.12\textwidth]{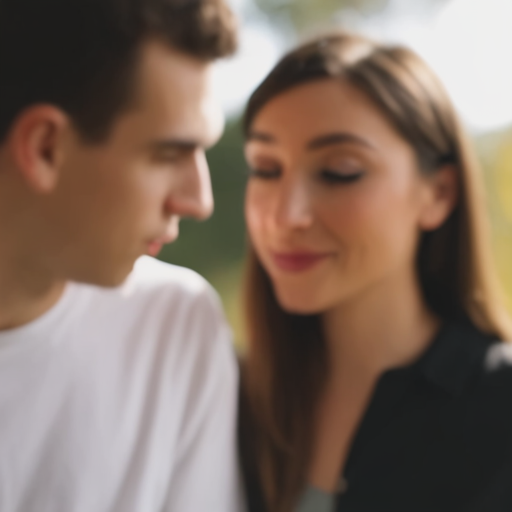}}  &
            \raisebox{-.5\height}{\includegraphics[width=0.12\textwidth]{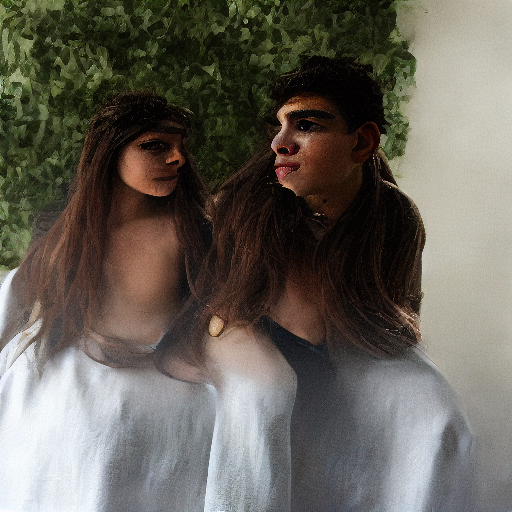}} &
            \raisebox{-.5\height}{\includegraphics[width=0.12\textwidth]{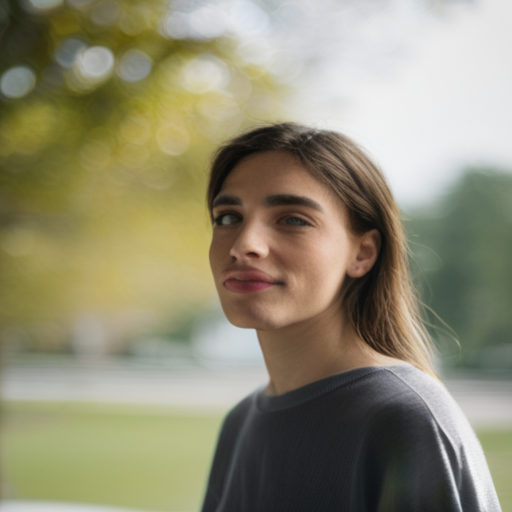}}                                                                                                                                           \\
            \midrule
            A man wearing a scarf, a woman wearing a hat.                                  &
            \raisebox{-.5\height}{\includegraphics[width=0.12\textwidth]{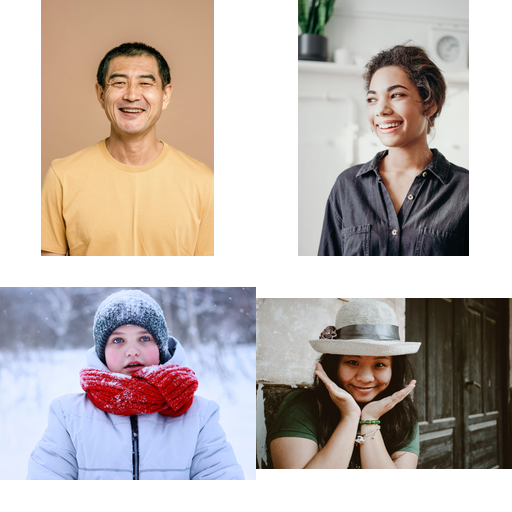}}  &
            \raisebox{-.5\height}{\includegraphics[width=0.12\textwidth]{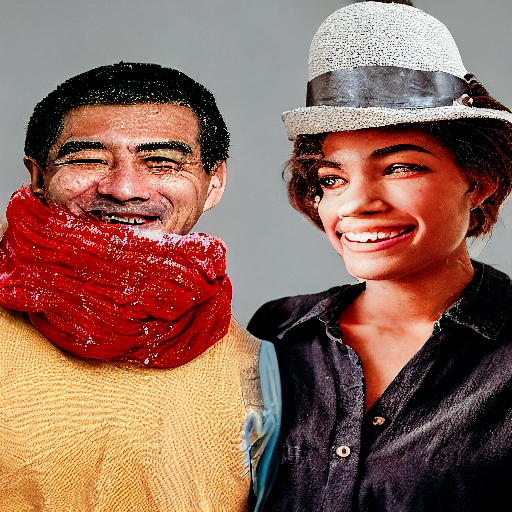}} &
            \raisebox{-.5\height}{\includegraphics[width=0.12\textwidth]{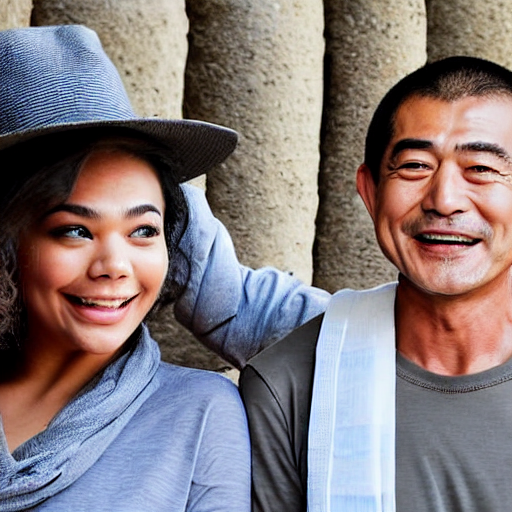}}   &
            \raisebox{-.5\height}{\includegraphics[width=0.12\textwidth]{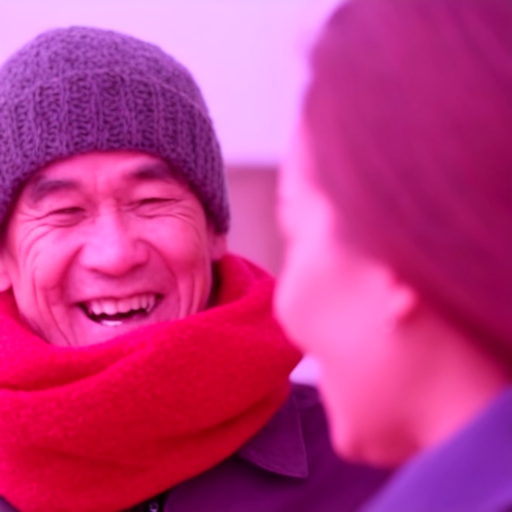}}  &
            \raisebox{-.5\height}{\includegraphics[width=0.12\textwidth]{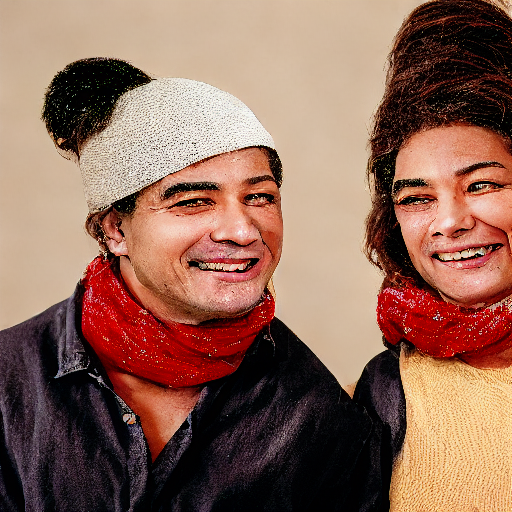}} &
            \raisebox{-.5\height}{--}                                                                                                                                                                                               \\
            \bottomrule
        \end{tabular}%
    }
    \caption{Qualitative comparison of multi-concept composition across varying complexity levels. \textsc{MSO-Diff} correctly routes visual features to specific regions and accurately binds objects to subjects, whereas baselines like FreeCustom and FastComposer frequently suffer from identity bleeding and attribute leakage.}
    \label{fig:qualitative_comparison}
\end{figure*}

\subsection{Experimental Setup}
\textbf{Datasets}. We evaluate our framework on a controlled custom benchmark designed to stress complex multi-concept personalization rather than single-concept reconstruction. The reference images are high-resolution photographs curated from the Unsplash platform, representing diverse human subjects, clothing, and wearable accessories under realistic variations in lighting, background, and pose. The benchmark contains 40 distinct scenarios divided into three categories: (1) Single-Subject Single-Object (\textbf{SSSO}; 10 scenarios) featuring a single person with one accessory, (2) Multi-Subject (\textbf{MS}; 10 scenarios) containing two distinct human identities in the same scene, and (3) Multi-Subject Multi-Object (\textbf{MSMO}; 20 scenarios, including 10 counterfactual variants swapping intended accessories between subjects, e.g., man--hat/woman--necklace $\rightarrow$ woman--hat/man--necklace, to rigorously stress attribute binding). Each scenario is defined by reference images, corresponding segmentation masks, a target text prompt, and layout bounding boxes. All compared methods use the same prompts, references, and target layouts whenever the baseline interface supports layout conditioning.

\noindent\textbf{Evaluation Metrics}. We evaluate six complementary metrics: \textbf{(1) CLIP-I~$\uparrow$} and \textbf{DINOv2~$\uparrow$} measure identity fidelity via embedding cosine similarity between generated subject crops and references (CLIP and DINOv2 ViT-L/14). \textbf{(2) ArcFace Similarity~$\uparrow$} assesses facial identity ($\text{Sim}_{\text{ArcFace}} = \frac{f_{\text{ref}} \cdot f_{\text{gen}}}{\|f_{\text{ref}}\|_2 \|f_{\text{gen}}\|_2}$); we also report Face Detection Failure (\textbf{FDF~$\downarrow$}) as the fraction of reference-matched faces undetected (excluded from ArcFace and scored in FDF). Means and stds reflect sample-level variability over scenarios $\times$ five seeds. \textbf{(3) CLIP-T~$\uparrow$} measures prompt adherence via text–image cosine similarity. \textbf{(4) Target-Region IoU ($\text{IoU}_{\text{tgt}}$)~$\uparrow$} measures spatial alignment with user-specified target bounding box rasters $B_{\text{tgt}}(l)$ via SAM segmentation masks $M_{\text{seg}}(l)$: $\text{IoU}_{\text{tgt}}(l) = \frac{| M_{\text{seg}}(l) \cap B_{\text{tgt}}(l) |}{| M_{\text{seg}}(l) \cup B_{\text{tgt}}(l) |}$ (undetected concepts score 0). In binding evaluations, \textbf{Binding Containment ($\text{IoU}_{\text{bind}}$)~$\uparrow$} measures Grounding-DINO accessory-subject containment: $\text{IoU}_{\text{bind}}(S, O) = \frac{\text{Area}(B_S \cap B_O)}{\text{Area}(B_O)}$. \textbf{(5) Localized Binding Score (LBS~$\uparrow$)} measures attribute containment via $\text{IoA}(B_S, B_O) = \frac{\text{Area}(B_S \cap B_O)}{\text{Area}(B_O)}$. For SSSO, $\text{LBS} = \text{IoA}(B_S, B_O)$; for MSMO, $\text{LBS} = \frac{1}{2}[\text{IoA}(B_{S_1}, B_{O_1}) - \text{IoA}(B_{S_2}, B_{O_1}) + \text{IoA}(B_{S_2}, B_{O_2}) - \text{IoA}(B_{S_1}, B_{O_2})]$. Undetected accessories in target boxes score zero.

\noindent\textbf{Baselines}. We benchmark \textsc{MSO-Diff} against state-of-the-art personalization methods representing different paradigms. These include: \textbf{FreeCustom}~\cite{ding2024freecustom}, a training-free key-value injection baseline; \textbf{FastComposer}~\cite{xiao2024fastcomposer}, which utilizes pre-trained image encoders and identity extraction modules; \textbf{MS-Diffusion}~\cite{wang2025msdiffusion}, a tuning-based multi-subject composition method; and \textbf{MIP-Adapter}~\cite{huang2025resolving}, a multi-identity image conditioning adapter.

\noindent\textbf{Implementation Details}. All generations are evaluated at a resolution of $512 \times 512$ pixels. For baseline implementations, we follow their official configurations: FreeCustom, FastComposer, and our proposed \textsc{MSO-Diff} are built upon Stable Diffusion 1.5, whereas MS-Diffusion and MIP-Adapter utilize their official pre-trained Stable Diffusion XL (SDXL) backbones. The denoising trajectory is governed by the DPMSolverMultistepScheduler running for 50 inference steps with a classifier-free guidance scale of 7.5 across five shared random seeds (24, 42, 100, 2024, 777). For MOSSA, the hard spatial penalty is set to $\gamma_{\text{hard}}=-10^9$, and selective injection is restricted to the deepest U-Net decoder blocks $\Psi = [10, 11, 12, 13, 14, 15]$ to preserve layout structure. For TGCA, the token boosting weight is set to $\beta_j = 2.0$ for human subjects and $\beta_j = 5.0$ for wearable objects to balance attribute prominence with visual coherence. MSO-Diff updates only attention computations at inference time; no U-Net, text encoder, or adapter parameters are optimized for a new reference set. All experiments are executed on NVIDIA GPUs.

\begin{table*}[t]
    \centering
    \caption{Quantitative comparison on the Single-Subject Single-Object (SSSO) scenario (mean $\pm$ std). Bold values indicate best results; underlined values indicate second best.}
    \label{tab:results_ssso}
    \resizebox{\textwidth}{!}{%
        \begin{tabular}{l|ccccccc}
            \toprule
            Method                   & CLIP-I $\uparrow$         & DINOv2 $\uparrow$            & CLIP-T $\uparrow$            & $\text{IoU}_{\text{tgt}}$ $\uparrow$ & ArcFace $\uparrow$           & FDF $\downarrow$ & LBS $\uparrow$               \\
            \midrule
            \textbf{MSO-Diff (Ours)} & \textbf{0.702 $\pm$ .065} & \textbf{0.488 $\pm$ .097}    & 0.222 $\pm$ .019             & \textbf{0.403 $\pm$ .063}            & \textbf{0.451 $\pm$ .123}    & 0.0400           & \underline{0.992 $\pm$ .018} \\
            FreeCustom               & 0.702 $\pm$ .062          & 0.458 $\pm$ .078             & 0.211 $\pm$ .024             & 0.370 $\pm$ .038                     & \underline{0.382 $\pm$ .131} & \textbf{0.0000}  & 0.986 $\pm$ .024             \\
            FastComposer             & 0.695 $\pm$ .075          & 0.408 $\pm$ .094             & 0.199 $\pm$ .026             & 0.255 $\pm$ .063                     & 0.261 $\pm$ .132             & \textbf{0.0000}  & 0.935 $\pm$ .080             \\
            MIP-Adapter              & 0.701 $\pm$ .075          & \underline{0.468 $\pm$ .071} & \underline{0.219 $\pm$ .017} & 0.330 $\pm$ .023                     & 0.126 $\pm$ .054             & \textbf{0.0000}  & \textbf{0.996 $\pm$ .009}    \\
            MS-Diffusion             & 0.684 $\pm$ .048          & 0.451 $\pm$ .071             & \textbf{0.242 $\pm$ .017}    & \underline{0.372 $\pm$ .026}         & 0.116 $\pm$ .067             & 0.1556           & 0.991 $\pm$ .017             \\
            \bottomrule
        \end{tabular}%
    }
\end{table*}

\begin{table*}[t]
    \centering
    \caption{Quantitative comparison on the Multi-Subject Only (MS) scenario (mean $\pm$ std). LBS is not applicable as no objects are present.}
    \label{tab:results_mso}
    \resizebox{\textwidth}{!}{%
        \begin{tabular}{l|cccccc}
            \toprule
            Method                   & CLIP-I $\uparrow$            & DINOv2 $\uparrow$            & CLIP-T $\uparrow$            & $\text{IoU}_{\text{tgt}}$ $\uparrow$ & ArcFace $\uparrow$           & FDF $\downarrow$ \\
            \midrule
            \textbf{MSO-Diff (Ours)} & 0.725 $\pm$ .033             & \textbf{0.716 $\pm$ .037}    & \textbf{0.230 $\pm$ .013}    & \textbf{0.659 $\pm$ .109}            & \textbf{0.519 $\pm$ .083}    & \textbf{0.0000}  \\
            FreeCustom               & 0.585 $\pm$ .034             & 0.448 $\pm$ .063             & 0.214 $\pm$ .011             & 0.253 $\pm$ .105                     & 0.122 $\pm$ .051             & 0.0400           \\
            FastComposer             & 0.716 $\pm$ .032             & 0.518 $\pm$ .057             & 0.214 $\pm$ .010             & 0.447 $\pm$ .065                     & \underline{0.246 $\pm$ .059} & \textbf{0.0000}  \\
            MIP-Adapter              & \underline{0.730 $\pm$ .049} & 0.505 $\pm$ .061             & 0.163 $\pm$ .021             & 0.178 $\pm$ .046                     & 0.087 $\pm$ .031             & 0.5944           \\
            MS-Diffusion             & \textbf{0.746 $\pm$ .036}    & \underline{0.590 $\pm$ .074} & \underline{0.225 $\pm$ .017} & \underline{0.622 $\pm$ .045}         & 0.204 $\pm$ .072             & 0.0778           \\
            \bottomrule
        \end{tabular}%
    }
\end{table*}

\begin{table*}[t]
    \centering
    \caption{Quantitative comparison on the Multi-Subject Multi-Object (MSMO) scenario (mean $\pm$ std). MIP-Adapter is omitted as it does not support simultaneous multi-subject multi-object localized binding.}
    \label{tab:results_msmo}
    \resizebox{\textwidth}{!}{%
        \begin{tabular}{l|ccccccc}
            \toprule
            Method                   & CLIP-I $\uparrow$            & DINOv2 $\uparrow$            & CLIP-T $\uparrow$            & $\text{IoU}_{\text{tgt}}$ $\uparrow$ & ArcFace $\uparrow$           & FDF $\downarrow$   & LBS $\uparrow$               \\
            \midrule
            \textbf{MSO-Diff (Ours)} & \underline{0.649 $\pm$ .017} & \textbf{0.471 $\pm$ .052}    & \underline{0.234 $\pm$ .012} & \textbf{0.944 $\pm$ .153}            & \textbf{0.477 $\pm$ .059}    & \textbf{0.0100}    & \textbf{0.176 $\pm$ .042}    \\
            FreeCustom               & 0.588 $\pm$ .027             & 0.332 $\pm$ .047             & 0.202 $\pm$ .011             & 0.000 $\pm$ .000                     & \underline{0.162 $\pm$ .044} & 0.0500             & 0.000 $\pm$ .000             \\
            FastComposer             & 0.634 $\pm$ .039             & 0.303 $\pm$ .054             & 0.224 $\pm$ .020             & 0.190 $\pm$ .051                     & 0.165 $\pm$ .085             & \underline{0.0600} & 0.047 $\pm$ .093             \\
            MS-Diffusion             & \textbf{0.659 $\pm$ .026}    & \underline{0.343 $\pm$ .062} & \textbf{0.257 $\pm$ .019}    & \underline{0.260 $\pm$ .093}         & 0.078 $\pm$ .050             & 0.1944             & \underline{0.078 $\pm$ .078} \\
            \bottomrule
        \end{tabular}%
    }
\end{table*}

\subsection{Quantitative and Qualitative Evaluation}
\textbf{Performance on Single-Subject Single-Object (SSSO).}
As shown in Table~\ref{tab:results_ssso}, \textsc{MSO-Diff} achieves the best identity preservation in the foundational SSSO scenario, with the highest DINOv2 score of \textbf{0.488}, CLIP-I of \textbf{0.702}, and ArcFace similarity of \textbf{0.451}. In contrast, baselines such as MIP-Adapter (DINOv2 0.468) and FastComposer (DINOv2 0.408) lag in visual identity fidelity. Although MS-Diffusion achieves the highest CLIP-T (\textbf{0.242}), its identity similarity is substantially lower (ArcFace 0.116), indicating stronger global text alignment at the cost of reference preservation. Our method also achieves the highest spatial accuracy ($\text{IoU}_{\text{tgt}}$ \textbf{0.403}), while MIP-Adapter obtains a slightly higher LBS in the simpler single-object setting.

\textbf{Performance on Multi-Subject Only (MS).}
Table~\ref{tab:results_mso} presents results for composing multiple human identities side-by-side. The introduction of multiple subjects typically triggers severe identity bleeding. However, \textsc{MSO-Diff} routes visual features independently via MOSSA, achieving a DINOv2 score of \textbf{0.716}---substantially outperforming the runner-up MS-Diffusion (0.590) by \textbf{21.4\%} and FastComposer (0.518) by \textbf{38.2\%}. Our framework also achieves the highest ArcFace (\textbf{0.519}) with zero face detection failures (FDF~\textbf{0.0000}) and the best spatial grounding ($\text{IoU}_{\text{tgt}}$~\textbf{0.659}).

\textbf{Performance on Multi-Subject Multi-Object (MSMO).}
The MSMO scenario represents the most challenging compositional setting, requiring simultaneous preservation of multiple subject identities and correct attribute binding. As shown in Table~\ref{tab:results_msmo}, baselines struggle significantly: FreeCustom and FastComposer both drop below 0.34 in DINOv2, and MS-Diffusion achieves only 0.078 in ArcFace, indicating severe identity loss. In contrast, \textsc{MSO-Diff} maintains robust structural integrity, yielding the highest DINOv2 (\textbf{0.471}), spatial alignment ($\text{IoU}_{\text{tgt}}$ \textbf{0.944}), ArcFace similarity (\textbf{0.477}), and localized binding (LBS \textbf{0.176}), alongside the lowest face detection failure rate (FDF \textbf{0.0100}). While MS-Diffusion attains higher global CLIP-T (0.257), this comes at the expense of severe reference face degradation. Baselines without explicit spatial conditioning (such as FreeCustom) fail to restrict wearable objects to user-designated target regions, receiving zero localized binding adherence under unconstrained generation. \textsc{MSO-Diff} balances identity preservation and attribute grounding without per-concept optimization, effectively resolving identity bleeding and attribute leakage.

Qualitatively, as shown in Fig.~\ref{fig:qualitative_comparison}, baselines like FreeCustom frequently suffer from severe identity bleeding (e.g., facial features blending in multi-subject compositions). FastComposer and MS-Diffusion frequently exhibit attribute leakage, where wearable accessories are swapped or generated on incorrect subjects. In contrast, \textsc{MSO-Diff} achieves sharp boundaries between subjects and binds accessories and attributes precisely to their designated bounding boxes.

\noindent\textbf{Layout Robustness and In-the-Wild Generalization.}
To verify robustness under coarse layouts, in a standalone protocol (distinct from Table~\ref{tab:results_msmo}), we perturb target boxes by $\pm10\%$ shifts and $+20\%$ scale on MSMO scenarios (five shared seeds). Under perturbations, CLIP-I degrades by $<1.8\%$ ($0.584\pm.092$ shifts, $0.591\pm.095$ scale vs.\ $0.595\pm.088$ unperturbed) and containment remains stable ($\text{IoU}_{\text{bind}}$ $0.385\pm.075$ vs.\ $0.383\pm.070$), showing MSO-Diff requires only coarse layout intent. Numerical divergence from Table~\ref{tab:results_msmo} stems from: (1)~\textit{Preprocessing}: perturbation crops directly from coarse bounding boxes without SAM refinement (background context lowers unperturbed CLIP-I to $0.595\pm.088$ vs.\ canonical $0.649\pm.017$ with SAM foreground masks); (2)~\textit{Evaluator}: spatial robustness uses Grounding-DINO box containment $\text{IoU}_{\text{bind}}$ ($0.383$), whereas Table~\ref{tab:results_msmo} evaluates SAM target box overlap $\text{IoU}_{\text{tgt}}$ ($0.944$). On 15 FFHQ-Wild face pairs (75 evaluations across five seeds), \textsc{MSO-Diff} outperforms FreeCustom on multi-subject identity (DINOv2: $\mathbf{0.599\pm.166}$ vs.\ $0.477\pm.221$; CLIP-I: $\mathbf{0.765\pm.098}$ vs.\ $0.686\pm.133$), demonstrating in-the-wild generalization.

\subsection{Diagnostic Ablation Study}
Rather than treating ablation as an exhaustive hyperparameter search, we use it diagnostically to isolate how MOSSA, TGCA, penalty strength, and layer placement affect the main failure modes on the MSMO benchmark. Four primary configurations are benchmarked in Table~\ref{tab:ablation}: \textbf{(1) Full Method (Ours)}: MOSSA and TGCA with $\gamma_{\text{hard}}=-10^9$ at deep decoder layers $\Psi=[10..15]$; \textbf{(2) MOSSA only (w/o TGCA)}: disabling Token Group Cross-Attention to isolate self-attention control; \textbf{(3) TGCA only (w/o MOSSA)}: disabling Multi-Object-Subject Self-Attention to isolate cross-attention routing; and \textbf{(4) Vanilla Baseline}: disabling both components. All four variants share the exact same underlying FreeCustom base pipeline, differing strictly in whether MOSSA and/or TGCA are active.

\begin{figure*}[t]
    \centering
    \setlength{\tabcolsep}{2pt}
    \resizebox{\textwidth}{!}{%
        \begin{tabular}{c@{\hspace{3pt}}cccc}
                                                                                                                                       & \textbf{Full Method (Ours)} & \textbf{w/o TGCA} & \textbf{w/o MOSSA} & \textbf{Vanilla Baseline} \\
            \rotatebox{90}{\parbox{2.2cm}{\centering \textbf{SSSO} \\ \scriptsize (A man wearing \\ a cap.)}}                          &
            \includegraphics[width=0.225\textwidth]{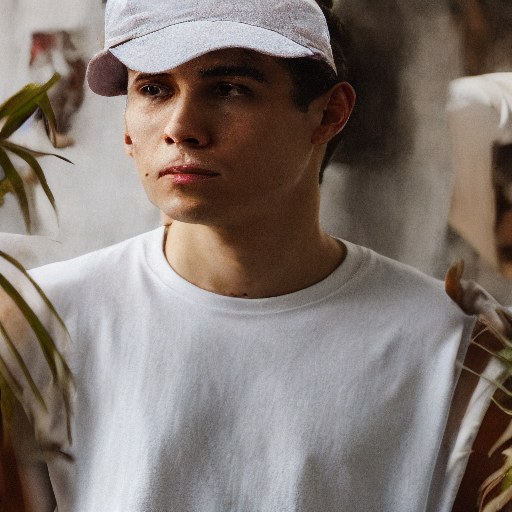}                                                       &
            \includegraphics[width=0.225\textwidth]{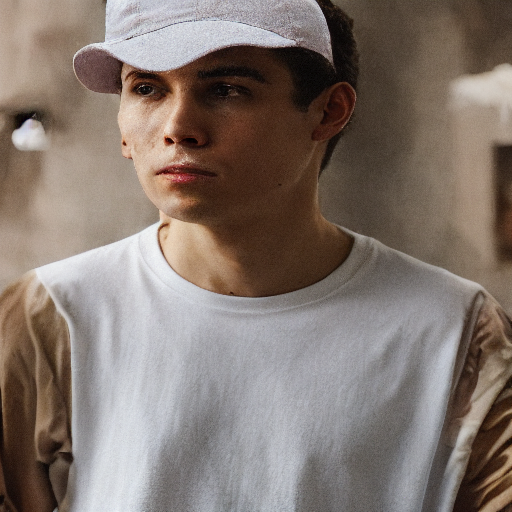}                                                     &
            \includegraphics[width=0.225\textwidth]{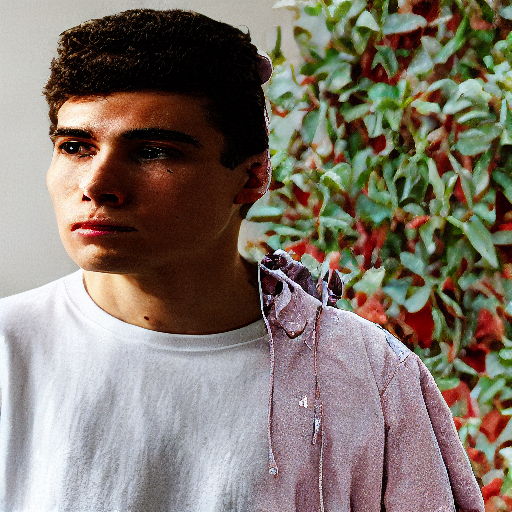}                                                    &
            \includegraphics[width=0.225\textwidth]{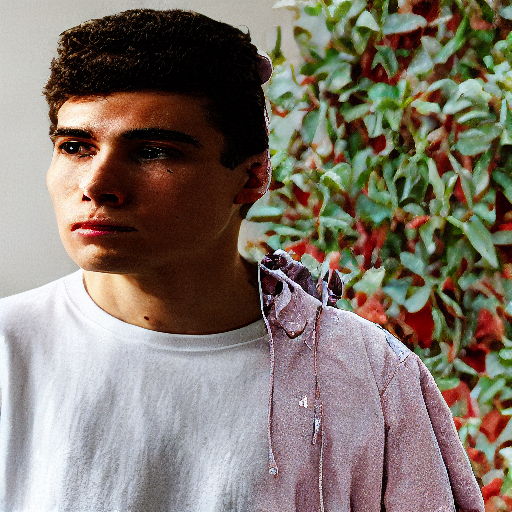}                                                                                                                                                       \\[6pt]
            \rotatebox{90}{\parbox{2.2cm}{\centering \textbf{MSMO} \\ \scriptsize (A man wearing a scarf, \\ a woman wearing a hat.)}} &
            \includegraphics[width=0.225\textwidth]{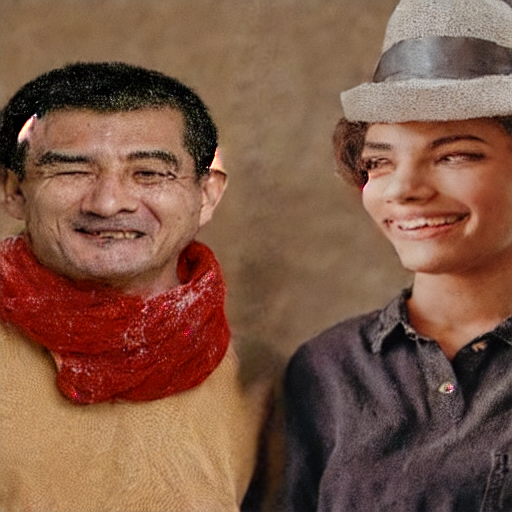}                                                       &
            \includegraphics[width=0.225\textwidth]{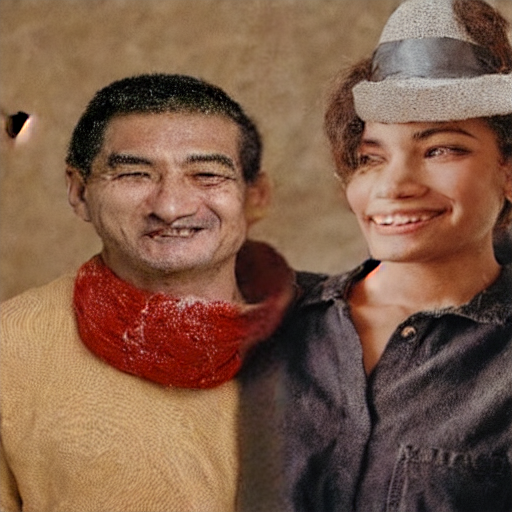}                                                     &
            \includegraphics[width=0.225\textwidth]{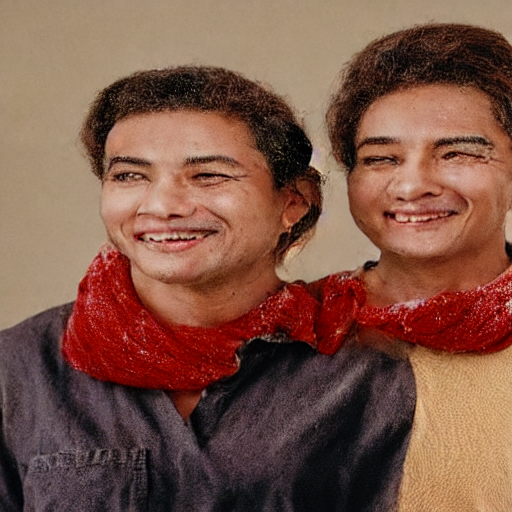}                                                    &
            \includegraphics[width=0.225\textwidth]{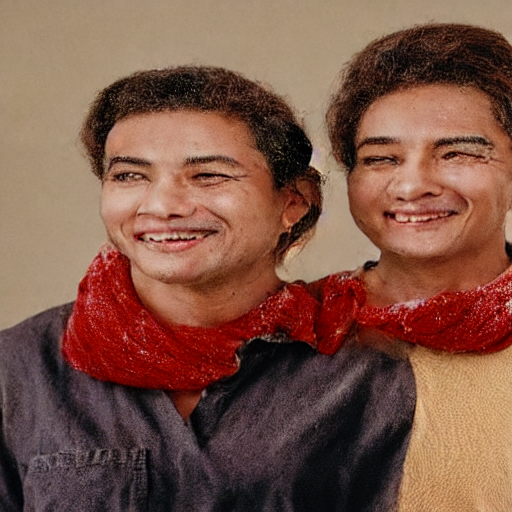}
        \end{tabular}}
    \caption{Qualitative ablation study comparison. Removing MOSSA causes identity bleeding: in MSMO both subjects inherit the male identity and wear the scarf. In these examples, removing TGCA keeps the accessories on their subjects (cap in SSSO; scarf on the man and hat on the woman in MSMO), as its effect is on explicit token-region binding, which is quantified by LBS in Table~\ref{tab:ablation}. Our Full Method preserves both identities and the intended accessory assignment.}
    \label{fig:ablation_qualitative}
\end{figure*}

As shown in Table~\ref{tab:ablation} and Fig.~\ref{fig:ablation_qualitative}, the most diagnostic differences appear in the MSMO setting, where subject identities and object attributes must be disentangled simultaneously. Disabling MOSSA sharply reduces DINOv2 ($0.471\to0.336$) and CLIP-I ($0.649\to0.591$) and lowers $\text{IoU}_{\text{tgt}}$ ($0.944\to0.684$), indicating cross-subject feature bleeding. Disabling TGCA preserves identity reasonably well but severely degrades attribute binding (LBS dropping to near zero), leading to unconstrained accessory placement. Exploratory tests with soft penalties ($\gamma=-10$) can marginally alter individual scalar scores but permit out-of-region attention leakage; the hard deep-layer configuration is therefore selected as the most stable trade-off across identity preservation, layout adherence, and subject-object binding.

\noindent\textbf{Component Disentanglement and Parameter Sensitivity.}
MOSSA and TGCA exhibit orthogonal contributions: MOSSA primarily improves self-attention identity routing (DINOv2: $0.332\to0.442$; CLIP-I: $0.588\to0.641$), while TGCA resolves cross-attention attribute leakage (LBS: $0.000\to0.154$) with marginal identity change. Combining both yields the strongest canonical performance (DINOv2 $0.471\pm.052$, CLIP-I $0.649\pm.017$, LBS $0.176\pm.042$, and $\text{IoU}_{\text{tgt}}$ $0.944\pm.153$). Hard masking ($\gamma_{\text{hard}}=-10^9$) blocks out-of-region reference attention, while soft blending ($\alpha=0.85$) mitigates boundary seams. To validate layer depth, an exploratory diagnostic sweep on a representative MSMO subset (scarf/hat, glasses/necklace, tie/crown over five seeds) isolates relative depth trends under identical diagnostic conditions (hence absolute scores differ from the full 20-scenario Table~\ref{tab:results_msmo}, e.g., $0.395$ vs.\ $0.471$ DINOv2). Modifying the deepest 2, 4, 6, or 16 self-attention blocks yields DINOv2 of $0.309$, $0.305$, $\mathbf{0.395}$, and $0.373$; LBS of $0.339$, $0.242$, $\mathbf{0.491}$, and $0.456$; and $\text{IoU}_{\text{tgt}}$ of $0.665$, $0.613$, $\mathbf{0.746}$, and $0.713$, confirming that six deep blocks ($\Psi=[10..15]$) optimally balance guidance against layout. Context preservation $\alpha\in[0.6,1.0]$ is stable (DINOv2 in $[0.362,0.368]$, LBS in $[0.165,0.176]$); we use $\alpha=0.85$.

\begin{table}[t]
    \centering
    \caption{Component ablation on the MSMO benchmark across five shared seeds (mean $\pm$ std). Under the frozen canonical pipeline ($512{\times}512$, 50 DPM-Solver++ steps, CFG~7.5), all four variants share the identical FreeCustom base pipeline; only MOSSA and TGCA are toggled.}
    \label{tab:ablation}
    \resizebox{\columnwidth}{!}{%
        \begin{tabular}{lcccc}
            \toprule
            \textbf{Configuration (MSMO)} & \textbf{DINOv2} $\uparrow$ & \textbf{CLIP-I} $\uparrow$ & \textbf{LBS} $\uparrow$   & \textbf{$\text{IoU}_{\text{tgt}}$} $\uparrow$ \\
            \midrule
            Vanilla FreeCustom (both off) & $0.332 \pm .047$           & $0.588 \pm .027$           & $0.000 \pm .000$          & $0.000 \pm .000$                              \\
            MOSSA only (w/o TGCA)         & $0.442 \pm .050$           & $0.641 \pm .020$           & $0.048 \pm .021$          & $0.902 \pm .228$                              \\
            TGCA only (w/o MOSSA)         & $0.336 \pm .049$           & $0.591 \pm .028$           & $0.154 \pm .038$          & $0.684 \pm .010$                              \\
            \textbf{Full MSO-Diff (Ours)} & $\mathbf{0.471 \pm .052}$  & $\mathbf{0.649 \pm .017}$  & $\mathbf{0.176 \pm .042}$ & $\mathbf{0.944 \pm .153}$                     \\
            \bottomrule
        \end{tabular}%
    }
\end{table}

\section{Limitations and Broader Impact}
\label{sec:limitations}
MSO-Diff relies on coarse user-specified layout boxes and token-to-region mappings, shifting part of the layout specification to the user. Tiny accessories, heavy occlusions, and extreme poses remain challenging due to limits in text-guided segmentation. While our current implementation is built on Stable Diffusion 1.5 at $512 \times 512$, extending this training-free attention routing to larger backbones (e.g., SDXL) is an exciting future direction. As identity-preserving synthesis improves, applications should incorporate consent-aware reference curation and provenance safeguards.

\section{Conclusion}
\label{sec:conclusion}
We presented \textsc{MSO-Diff}, a tuning-free personalization framework for multi-subject and multi-object composition. By combining MOSSA for spatially masked feature routing and TGCA for region-specific token binding, MSO-Diff resolves the two dominant failures of multi-reference generation: identity bleeding and attribute leakage. Experiments across SSSO, MS, and MSMO scenarios demonstrate superior identity preservation and spatial grounding without requiring per-concept optimization.

\subsubsection*{Acknowledgments.}
The authors gratefully acknowledge the financial and institutional support provided by Universitas Brawijaya under the UB Stars Batch 4. This support facilitated the research collaboration, academic exchange with University of Osaka, and analytical work presented in this paper. This work was partly supported by JSPS KAKENHI No.~23H00497, 22K12091, and 24K20795, JST ASPIRE Grant No.~JPMJAP2502, and JST FOREST Grant No.~JPMJ\-FR216O. The complete source code, evaluation pipeline, and benchmark configurations are accessible at \url{https://github.com/MRifqiFz/MSO-Diff}.

\bibliographystyle{splncs04}
\bibliography{main}
\end{document}